\documentclass[journal]{IEEEtran}

\usepackage{amsmath}
\usepackage{amssymb}
\usepackage{graphicx}
\usepackage{makecell}
\usepackage{booktabs}

\begin{document}

\title{Feather-Inspired Capacitive Sensing of Airflow and Wing Kinematics for Flapping-Wing Aerial Vehicles}

\author{Shiyu~Song, Qixiao~Zhou, Dongrui~Ruan, Chen~Qian, and Tiefeng~Li%
\thanks{This work was supported in part by the National Natural Science Foundation of China under Grant 62503288, in part by the Fundamental and Interdisciplinary Disciplines Breakthrough Plan of the Ministry of Education of China under Grant JYB2025XDXM205, in part by the Fundamental Research Funds for the Zhejiang Provincial Universities under Grant 226-2025-00229, and in part by the Self-funding of the State Key Laboratory of Ocean Sensing under Grant 2025OSZA001. \textit{(Corresponding authors: Dongrui Ruan, Chen Qian, and Tiefeng Li.)}}%
\thanks{Shiyu Song, Qixiao Zhou, and Tiefeng Li are with Zhejiang University, Hangzhou, China (e-mail: litiefeng@zju.edu.cn).}%
\thanks{Dongrui Ruan is with the State Key Laboratory of Ocean Sensing, ZJU-Hangzhou Global Scientific and Technological Innovation Center, Zhejiang University, Hangzhou, 311215, China.}%
\thanks{Chen Qian is with the University of Science and Technology of China, Hefei, China (e-mail: qian\_chen@ustc.edu.cn).}}

\maketitle

\begin{abstract}
Airflow sensing provides information for flight control, but conventional air-data systems add mass and require multiple sensing elements to measure airflow speed and direction. This paper presents a lightweight feather-inspired capacitive sensor for estimating multiple airflow and motion parameters, including wind speed, flapping angle, flapping frequency, and flow incidence angle. An asymmetric artificial feather transfers aerodynamic and motion-induced loads to a four-channel capacitive transducer. In wind-tunnel tests under continuous coupled motion, a convolutional neural network (CNN) achieves an exact wind-speed classification accuracy of 85.87\% across the 1--15~m/s set points and a mean class recall of 95.89\% across the 6--15~m/s set points. A gated recurrent unit (GRU)-based hybrid prediction framework is used for short-term prediction of the flapping and flow incidence angles. At a prediction horizon of 50~ms, the mean absolute errors (MAEs) are $3.64^\circ$ and $4.29^\circ$, respectively. The corresponding $R^2$ values are 0.895 and 0.898. An integrated model estimates flapping frequency from the reconstructed oscillator state of its flapping-angle branch, with an MAE of 0.068~Hz. The sensor's low mass and compact neural network models make the system a candidate for onboard sensing in flapping-wing aerial vehicles.
\end{abstract}


\IEEEpeerreviewmaketitle

\section{Introduction}

\IEEEPARstart{B}{ird} flight has inspired the aerodynamic design and actuation of flapping-wing aerial vehicles (FWAVs) \cite{chin2016flapping}, but maintaining stable flight under wind disturbances remains a practical challenge. Wang et al.~\cite{wang2022battlewind,10.3389/frobt.2022.1060933} demonstrated the benefit of onboard airflow sensing for gust rejection in free flight. In alternating frontal gusts of up to 2.4~m/s, airflow-informed adaptive control reduced the root-mean-square position error along the wind direction by 25.15\% relative to the standard cascaded PID controller. On a flapping wing, the aerodynamic loads depend jointly on the incident airflow and the velocity and orientation of the moving wing~\cite{chin2016flapping,altshuler2015biophysics}. Bayiz and Cheng \cite{bayiz2021state} found that the history of wing kinematics over approximately half a flapping cycle contains substantial information about the instantaneous aerodynamic forces and moments. These findings motivate joint sensing of airflow and wing motion. Wind speed and flow incidence angle describe the incoming flow condition, while flapping angle and frequency characterize the wing's position and rate of oscillation. Estimating these parameters together can help interpret load changes arising from environmental disturbances and changes in wing motion. Short-term predictions of the two angles are also of interest for anticipating the wing's orientation and flow incidence when future control commands take effect.\looseness=-1

Conventional onboard air-data systems typically use a Pitot-static probe to infer airspeed from the pressure differential and a flow-angle vane to determine the direction of incident flow. The challenge for FWAVs is that these measurements are affected by the vehicle's oscillatory motion and provide flow information at the probes' mounting locations. Amini and Ayati \cite{amini2019airdata} evaluated both instruments on a two-degree-of-freedom mechanism simulating ornithopter motion. Although the vane's mean angle-of-attack measurement was consistent with the reference over a flapping period, its oscillation amplitude was nearly twice the actual amplitude. They therefore introduced estimation methods to recover time-varying air-data parameters. Limited payload also makes the integration of multiple dedicated instruments challenging, particularly on small FWAVs \cite{wang2022battlewind}. These considerations motivate a compact sensor from which both airflow and motion information can be recovered during flapping.

Avian feather follicles offer a biological model for such a sensor. Brown and Fedde \cite{brown1993airflow} recorded neural responses to feather movements and airflow, including responses of follicle-associated receptors whose firing rate depended on feather elevation or airflow velocity. Together with studies of vibration-sensitive receptors in the wing \cite{horster1990vibration,terrill2023feather}, these findings suggest that feather deflection and vibration can convey information about airspeed and flow separation. Related engineering approaches have used strain and vibration sensors to exploit this mechanical information. Kim et al.~\cite{kim2024wingstrain} demonstrated wing-strain-based flight control using reinforcement learning, and Kubota et al.~\cite{kubota2025wind} showed that the wing structure and sensor location influence wind-direction classification from strain signals. Wu et al.~\cite{wu2025adaptive} integrated a piezoresistive sensing layer into the leading-edge support rods of an ornithopter to monitor deformation and flight attitude. Tu et al.~\cite{tu2024printed} embedded strain and vibration transducers in 3D-printed artificial feathers and demonstrated sensitivity to aerodynamic loads and gusts in simulated gliding conditions. The dependence of these signals on deformation motivates a sensing element with a deliberately designed mechanical response to flow and motion.

Multi-parameter sensing has also been demonstrated on flapping-wing platforms. Li et al.~\cite{li2024avian} used polyvinylidene fluoride (PVDF) films attached to natural feathers to estimate wind speed, pitch angle, and flapping frequency from vibration signals. Their real-time recognition experiments used three predefined classes for each parameter. More recently, Zhao et al.~\cite{zhao2026taf} used an apertured triboelectric cantilever and three target-specific regression models to estimate local wind speed, angle of attack, and flapping frequency from aeroelastic vibrations. Their small-scale training experiments interleaved different settings of these parameters, and transfer learning enabled full-scale sensing and in-flight monitoring. A remaining sensing objective is to identify a fixed incoming wind speed as both angles vary continuously and the flapping frequency changes, and to predict the angle trajectories over specified future horizons. Because the wing passes through the same flapping angle during both upstroke and downstroke, predicting its motion requires information about the phase and frequency of oscillation.

The mechanical geometry and readout of the sensor are critical to this objective. Changes in wind speed, feather orientation, and flapping velocity can all alter the load on the sensing element, making a single response amplitude ambiguous. Alenius et al.~\cite{alenius2026feather} showed through aerodynamic simulations that the torque about a natural primary feather shaft changes with angle of attack, supporting the use of a feather-shaped element to generate direction-dependent loading. Miniature thermal and pressure sensors exploit heat transfer or pressure distributions \cite{simon2023hotwire,gong2024calorimetric,li2025pressurefusion}, while flexible hair-like and optical sensors exploit flow-induced mechanical deformation \cite{xie2025hair,dong2022flexibleflow,hollenbeck2023bioinspired,tu2025microoptical}. Ye et al.~\cite{ye2022timwind} and Li et al.~\cite{li2024timbeams} demonstrated the importance of cantilever geometry for mechanical wind sensing. Rajasekaran et al.~\cite{rajasekaran2022flow} used a flexible membrane with orthogonally arranged capacitive electrodes to sense airflow magnitude and direction, while Xu~et~al.~\cite{xu2024whisker} coupled an elliptical whisker to four triboelectric sensing units for underwater flow sensing. Kent et al.~\cite{kent2026asymmetric} further showed that asymmetric whisker cross-sections produce direction-dependent sensitivities that improve flow estimation when complementary responses are combined. Hu et al.~\cite{hu2025flight} employed a four-element piezoelectric array and a Transformer network \cite{vaswani2017attention} for multi-parameter air-data estimation. These studies suggest that direction-dependent mechanical loading, spatially distinct electrical measurements, and temporal feature extraction can be combined to improve sensing under coupled stimuli.

This work develops a 21-g feather-inspired capacitive sensor intended for the wings of larger FWAVs. An asymmetric artificial feather produces direction-dependent loading, and a prestretched polydimethylsiloxane (PDMS) membrane converts the resulting root deflection into four capacitance signals. The capacitive readout retains information about both steady deformation and time-varying motion. In the wind tunnel, the sensor is subjected to simultaneous, continuously varying flapping and flow incidence angles at each fixed wind-speed set point. We investigate whether the same four signals can support wind-speed classification, short-term angle prediction, and flapping-frequency estimation. To exploit the temporal structure of the angle trajectories, a hybrid gated recurrent unit (GRU) model reconstructs an oscillator state and combines harmonic extrapolation with a learned residual.

The main contributions are summarized as follows:

\begin{enumerate}
\item A feather-inspired sensor couples an asymmetric feather to a prestretched capacitive membrane, transducing aerodynamic and motion-induced deflection into four spatially distinct capacitance signals.
\item A hybrid GRU framework predicts both the flapping and flow incidence angles from capacitance histories. The integrated model also estimates flapping frequency from the reconstructed flapping-angle oscillator state.
\item Wind-tunnel experiments characterize static response and repeatability under coupled motion, and evaluate wind-speed classification, short-term angle prediction, and flapping-frequency estimation across 15 fixed wind-speed set points with continuously varying angles.
\end{enumerate}

The remainder of this paper is organized as follows. Section~\ref{sec:methods} describes the sensor design, experimental protocols, data preprocessing, and learning framework. Section~\ref{sec:results} presents the sensor characterization results and evaluates wind-speed classification, short-term angle prediction, and flapping-frequency estimation. Section~\ref{sec:conclusion} concludes the paper.

\section{SENSOR DESIGN AND METHODS}
\label{sec:methods}
This section begins with the sensor design and sensing principle. The vane camber was based on the profile of a natural flight feather. The asymmetric vane was also compared with a flat vane. The wind-tunnel setup and three experimental protocols are presented next. Static sweeps (Case~I) characterized the response to wind speed, flapping angle, and flow incidence angle. Dynamic tests (Case~II) examined the response during flapping and its repeatability under coupled motion. Continuous recordings (Case~III) provided the training, validation, and test data. The final subsection describes data preprocessing and the two modeling approaches. A 1D CNN classifies wind speed, while a hybrid GRU combines harmonic extrapolation with residual correction to predict both angles. In the integrated GRU, flapping frequency is read directly from the oscillator state reconstructed for the flapping angle.\looseness=-1
\subsection{Sensing Structure}
\begin{figure}[!t]
\centering
\includegraphics[width=0.9\columnwidth]{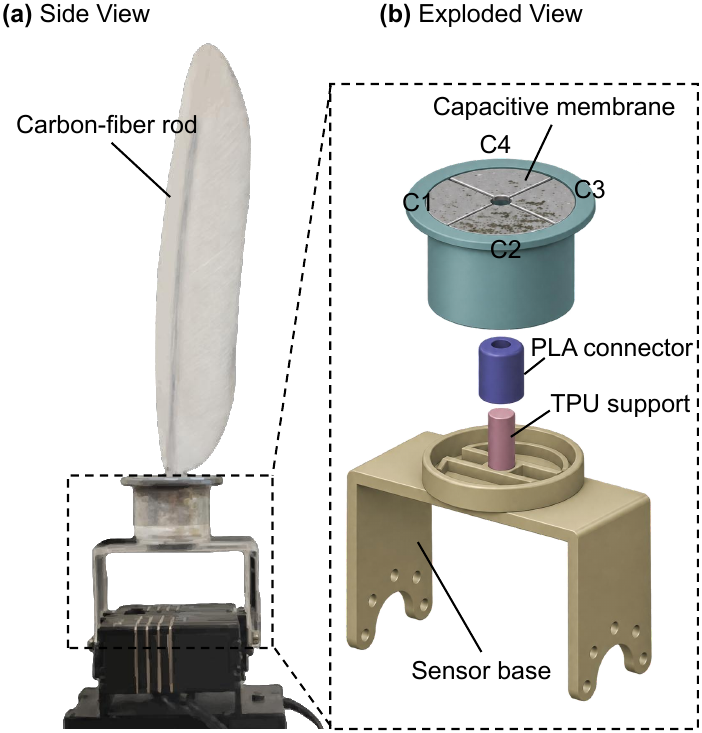}
\caption{Structure of the feather-inspired airflow sensor. (a) Side view. (b) Exploded view: the four-channel capacitive membrane (C1--C4), the PLA connector, the TPU support, and the sensor base.}
\label{fig:sensor_structure}
\end{figure}

The airflow sensor comprises an asymmetric artificial feather and a follicle-inspired capacitive transducer at its root. The fully assembled sensor has a mass of 21~g. As shown in Fig.~\ref{fig:sensor_structure}, the feather is 150~mm long and has a maximum width of 35~mm. The vane is made of glycol-modified polyethylene terephthalate (PETG) and is 0.5~mm thick. Its camber ratio is approximately 5\%, informed by the flight feather profile analyzed by Alenius et al.~\cite{alenius2026feather}. The asymmetric profile was chosen to produce different loading patterns as the direction of the incident flow changes. A curved carbon-fiber rod with a diameter of 1~mm forms the central shaft and increases the feather's bending stiffness. Together, the vane and curved shaft form an asymmetric load-receiving surface. In comparative tests, prototypes with natural feathers exhibited greater signal fluctuations because their vanes were prone to damage under strong airflow and could not recover spontaneously. As shown in Supplementary Figs.~S1 and~S2, prototypes with flat artificial feathers showed smaller changes in capacitance per degree, and the error bars overlapped at some adjacent angle settings. Supplementary Fig.~S2 shows that the four channels of the flat feather lack a consistent trend as wind speed increases. These results motivated the selection of the proposed feather for the subsequent wind-tunnel experiments.\looseness=-1

The feather root is attached to a cylindrical thermoplastic polyurethane (TPU, Shore 95A) support via a polylactic acid (PLA) connector. The support is fixed to the sensor base and has a length of 12~mm and a diameter of 4~mm. It allows the feather to deflect under loads from different directions and transmits motion at the feather root to the capacitive transducer. The support diameter was chosen to balance mechanical compliance with the intended operating wind-speed range of large-scale FWAVs.

\begin{figure}[!t]
\centering
\includegraphics[width=0.8\columnwidth]{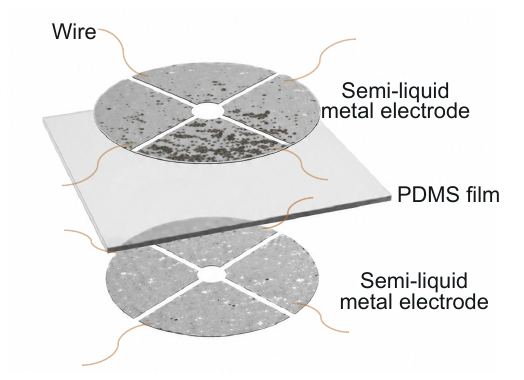}
\caption{Four-channel capacitive membrane showing the PDMS film, sector-shaped electrodes, and wires.}
\label{fig:capacitive_membrane}
\end{figure}

The follicle-inspired transducer comprises a supporting base and a four-channel capacitive membrane, as shown in Fig.~\ref{fig:capacitive_membrane}. The membrane consists of a 200-$\mu$m-thick PDMS film (Hangzhou Westru Technology Co., Ltd.) with matching electrode patterns applied to both faces. The film has an elastic modulus of 0.6~MPa, an elongation at break of 180\%, and a relative permittivity of 2.7 at 100~kHz. Each pattern has four sector-shaped regions around a central opening. The pattern is 16~mm in outer diameter, the opening is 8~mm in diameter, and the gaps between adjacent regions are 2~mm wide. The semi-liquid metal electrode material was prepared by mixing and grinding eutectic gallium--indium (EGaIn, Yuxin Alloy) with silver powder (Macklin, S741866) at a 1:1 mass ratio. The patterned membrane was then prestretched circumferentially to a stretch ratio of $\lambda_{\theta}=1.2$. Each pair of opposing electrode regions forms one capacitive sensing channel. Wires from the two faces were routed separately and connected to the data-acquisition board. Feather deflection and vibration deform the prestretched membrane, changing the capacitance of each channel. Under a parallel-plate approximation, the capacitance of each channel is given by
\begin{equation}
C_i = \frac{\varepsilon_0\varepsilon_r A_i}{d_i}, \qquad i=1,\ldots,4,
\end{equation}
where $A_i$ and $d_i$ are the effective electrode overlap area and dielectric thickness in region $i$, respectively. Here, $\varepsilon_0$ is the vacuum permittivity and $\varepsilon_r$ is the relative permittivity of PDMS. The four channels measure capacitance changes in different regions of the membrane.

\subsection{Experimental Setup and Protocols}
\label{subsec:experimental_method}
\subsubsection{Electrode Cycling}
A separate electrode specimen was prepared by coating a $200~\mu\mathrm{m}$-thick PDMS film with the electrode material. The film was prestrained by 5\% to remove slack, and copper-foil wires were attached to both ends of the electrode. The specimen underwent 1000 loading--unloading cycles at a nominal strain amplitude of 10\%. An LCR meter monitored electrode resistance during cycling.

\subsubsection{Wind-Tunnel Setup}
\begin{figure}[!t]
\centering
\includegraphics[width=\columnwidth]{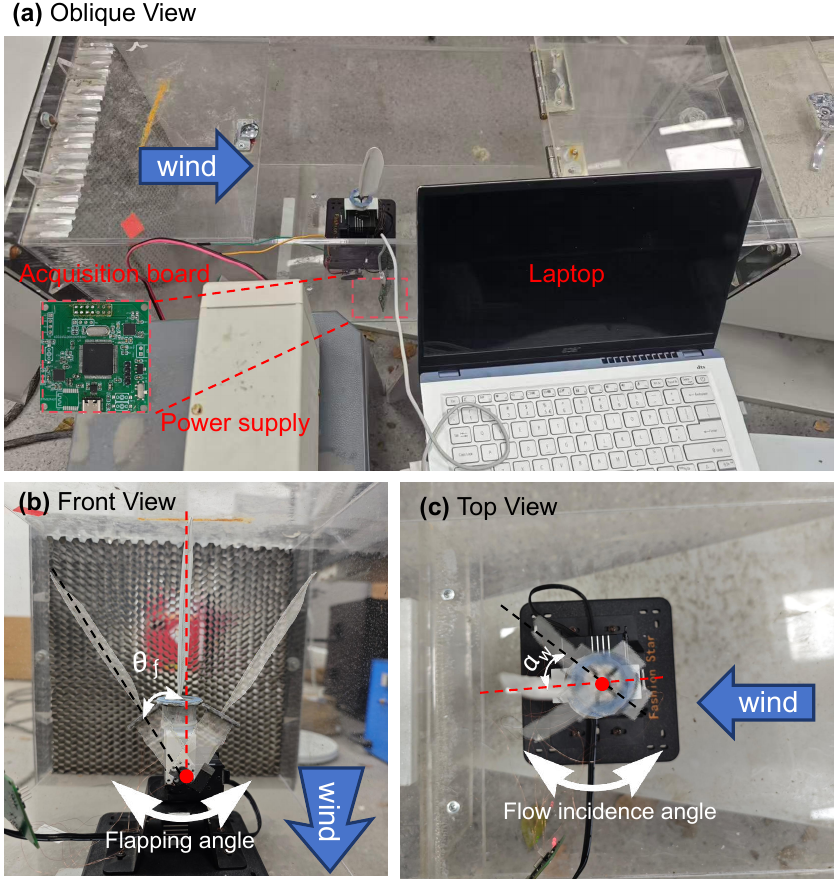}
\caption{Wind-tunnel experimental setup and angle definitions. (a) Oblique view showing the sensor, airflow direction, acquisition board, power supply, and laptop. (b) Front view defining the positive flapping angle $\theta_f$. (c) Top view defining the positive flow incidence angle $\alpha_w$. In (b) and (c), each red dot marks a rotation axis perpendicular to the image plane. The red and black dashed lines show the neutral and positively deflected positions, respectively.}
\label{fig:wind_tunnel_setup}
\end{figure}

The sensor was mounted on a two-degree-of-freedom (2-DOF) servo platform (Fashion Star Technology Limited, China), which controlled the flapping angle $\theta_f$ and the flow incidence angle $\alpha_w$. The servo system has a specified angular positioning accuracy of better than $0.5^\circ$ and a maximum rotational speed of 150~rpm. The platform was installed in a wind tunnel with a 200-mm-diameter test section. Wind speed was calibrated using a reference thermal anemometer. As shown in Fig.~\ref{fig:wind_tunnel_setup}(a), the sensor is in its neutral configuration, defined as $\theta_f=0^\circ$ and $\alpha_w=0^\circ$. Both angles are geometric rotations of the mounting platform relative to its neutral configuration. The positive directions are shown in Fig.~\ref{fig:wind_tunnel_setup}(b) and (c), respectively. For wing-mounted tests, the angular reference will be recalibrated based on the mounting angle of the artificial feather relative to the wing's leading edge. The sensor mounting angle defines the transformation from the sensor frame to the wing frame. This transformation is applied to the angle estimates to obtain the wing flapping angle and the local angle of attack, as illustrated in Fig.~\ref{fig:data_flow}.

A custom acquisition board uses two PCAP capacitance measurement modules and an STM32F407 microcontroller to acquire four capacitance channels at rates of up to 1~kHz. The servo controller and acquisition board communicate with a laptop over serial interfaces.

\subsubsection{Wind-Tunnel Protocols}
Experiments were conducted at 15 wind-speed set points ranging from 1 to 15~m/s, with the set point held constant during each recording. Three experimental cases were designed to evaluate the sensor under static, controlled dynamic, and continuous
nonstationary conditions. Cases I and II characterized the sensor responses. Only Case III recordings were used for model training, validation, and~testing.

\textit{Case I: Static Response.}
At each wind-speed set point, $\alpha_w$ ranged from $-90^\circ$ to $90^\circ$ and $\theta_f$ from $-30^\circ$ to $30^\circ$, both in $10^\circ$ increments. Each condition was recorded for 5~s, and the entire measurement sequence was repeated three times, yielding 5985 recordings.

\textit{Case II: Dynamic Response.}
In Case II-A, $\theta_f$ followed a sinusoidal trajectory with an amplitude of $30^\circ$ at five frequencies from 1 to 5~Hz, while $\alpha_w$ was held constant at each of 19 angles from $-90^\circ$ to $90^\circ$. In Case II-B, $\theta_f$ and $\alpha_w$ varied simultaneously under 41 motion combinations, including constant-frequency, frequency-swept, and varying flow incidence angle conditions. At each wind-speed set point, every motion condition was recorded in three separate 20-s runs. Cases~II-A and~II-B yielded 4275 and 1845 recordings,~respectively.

\textit{Case III: Continuous Motion with Variable Flapping Frequency.}
Continuous recordings of 1800~s were acquired at each of the 15 wind-speed set points, while $\theta_f$ and $\alpha_w$ varied simultaneously. To stay within the servo system's motion limits, the commanded trajectories were constrained to avoid excessively rapid motion. Specifically, the amplitude and frequency of $\theta_f$ were bounded, while a second-order dynamic model was used to generate smooth variations in $\alpha_w$. The commanded $\theta_f$ was generated as
\begin{equation}
\theta_f(t)=\frac{A}{K}
\left[a_1\sin\phi(t)+a_2\sin 2\phi(t)\right]
+\epsilon(t),
\end{equation}
where $A\in[24^\circ,26^\circ]$, $a_1\in[0.85,1.0]$, and $a_2\in[-0.15,0.15]$. Here, $K$ denotes the maximum absolute value of the unnormalized harmonic waveform, and $\epsilon(t)$ represents a small perturbation. The phase was calculated as
\begin{equation}
\phi(t)=2\pi\int_0^t f(\tau)\,\mathrm{d}\tau,
\end{equation}
where $f(t)$ is the commanded fundamental frequency, with values randomly selected between 0.3 and 4.5~Hz.

The commanded $\alpha_w$ satisfies the following~second-order~equation
\begin{equation}
\ddot{\alpha}_w+
2\zeta\omega_n\dot{\alpha}_w+
\omega_n^2(\alpha_w-\alpha_{w,d})
=\xi_w(t),
\end{equation}
where $\zeta=1$ is the damping ratio, $\omega_n=1.2~\mathrm{rad/s}$ is the natural angular frequency, and $\xi_w(t)$ is a smooth, temporally correlated excitation with magnitude bounded by $0.4~\mathrm{deg/s^2}$. The set point $\alpha_{w,d}$ was updated at intervals of 4--6~s and was restricted to $[-39^\circ,39^\circ]$.

\subsection{Data Preprocessing and Learning Framework}
\label{subsec:learning_framework}
\begin{figure*}
    \centering
    \includegraphics[width=\textwidth]{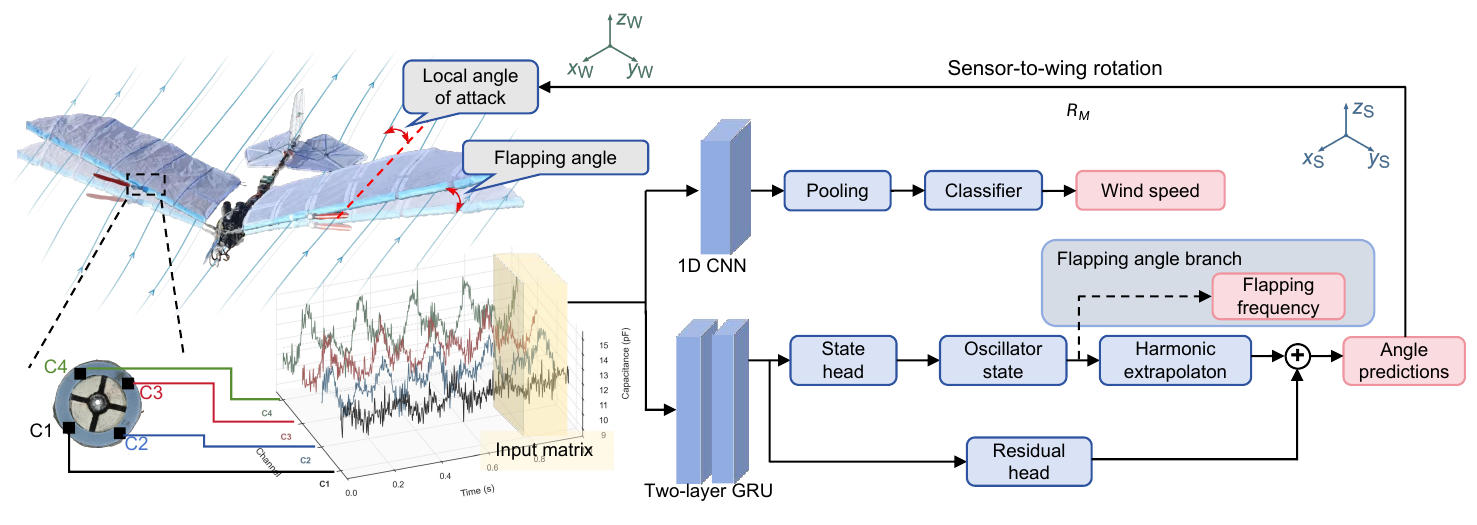}
    \caption{Overview of the feather-inspired sensing system. A 1D CNN classifies wind speed. The flapping angle $\theta_f$ and the flow incidence angle $\alpha_w$ are predicted using the same GRU-based prediction framework. For each angle, a learned residual is added to the harmonic extrapolation of the reconstructed oscillator state. The dashed arrow shows how flapping frequency is read directly from the oscillator state reconstructed for $\theta_f$ in the integrated GRU model. The axes $ xyz_{S} $ and $ xyz_{W} $ define the sensor and wing coordinate frames, respectively.}
    \label{fig:data_flow}
\end{figure*}

The four-channel capacitance signals capture the coupled effects of aerodynamic loading and sensor motion. Fig.~\ref{fig:data_flow} shows the proposed sensor location on the wing and an overview of the framework. The raw measurements are averaged over consecutive, nonoverlapping 20-ms intervals to produce 50-Hz input sequences. Wind-speed classification uses an 8-s input history with 400 samples per channel. Angle prediction uses a 7-s input history with 350 samples per channel. The flapping frequency is derived by extracting the frequency component from the reconstructed oscillator state. Supplementary Tables~S1 and~S2 report input-rate comparisons for wind-speed classification and angle prediction, respectively.

To assess the contribution of each channel, one channel at a time was replaced by its training-set mean throughout the input window. The CNN and GRU weights were held fixed. For wind-speed classification, a separate CNN was also trained on the two differences $C_1-C_3$ and $C_2-C_4$. Supplementary Tables~S3 and~S4 show how the choice of input channels affects wind-speed classification accuracy and angle prediction error, respectively.

\subsubsection{Wind-Speed Classification}
Wind-speed classification is a 15-class task, with one class per wind-speed set point from 1 to 15~m/s. The wind-speed set point is constant throughout each Case III recording. Although changes in both angles affect the four capacitance signals within a window, the same speed label applies to every stroke. We use a one-dimensional CNN to extract temporal features from the four-channel capacitance sequences. The network consists of four convolutional layers with 24, 32, 40, and 48 output channels, respectively. The corresponding kernel sizes are 7, 7, 5, and 5, with strides of 1, 2, 2, and 2. The extracted features are pooled into eight temporal regions and passed through a fully connected layer with 64 units and a dropout rate of 0.1. The output layer produces logits for the 15 wind-speed classes.

The model was trained using cross-entropy loss and the AdamW optimizer, with an initial learning rate of $1.5\times10^{-3}$,
weight decay of $10^{-4}$, and a batch size of 512. Training was limited to 40 epochs, with early stopping applied after eight consecutive epochs without improvement in validation balanced accuracy. Supplementary Table~S5 gives the remaining optimizer and model settings.

\subsubsection{Short-Term Angle Prediction}
The wing passes through the same flapping angle on the upstroke and downstroke. The current angle alone therefore gives no indication of the direction of motion. The proposed hybrid GRU uses the recent capacitance history to estimate the phase and frequency of the motion.
 
A GRU-based hybrid prediction framework is used for short-term prediction of $\theta_f$ and $\alpha_w$. 
The GRU encoder~\cite{cho2014learning} has two layers with 48 hidden units each and a dropout rate of 0.1 between layers. The state head reconstructs the oscillator state, and the residual head predicts a correction to the extrapolated angle. Supplementary Tables~S6 and~S7 report the results for the proposed hybrid GRU at 0 and 500~ms, respectively. Supplementary Table~S8 reports the results for the direct predictors at 500~ms. The proposed framework achieves lower RMSEs for both angles than the other methods. Compared with the hold baseline in Supplementary Table~S12, the hybrid GRU substantially reduces the RMSE for $\theta_f$ but only slightly reduces it for $\alpha_w$.

The prediction horizon is the interval between the end of the input window and the target time. At 0~ms, the current angle is obtained directly from the oscillator state at the end of the window. For positive horizons, the angle is first predicted by harmonic extrapolation from the same state. The residual head then provides an additive correction to account for deviations from harmonic motion. 

The training loss is defined as
\begin{equation}
\mathcal{L}
=
\mathcal{L}_{\mathrm{future}}
+
0.5\mathcal{L}_{\mathrm{state}},
\end{equation}
where $\mathcal{L}_{\mathrm{future}}$ is the mean squared error (MSE) between the predicted and reference future angles. The auxiliary loss $\mathcal{L}_{\mathrm{state}}$ combines reconstruction errors for the current and recent angles with confidence-weighted errors in the oscillator state.

Servo feedback from the 2-DOF platform was synchronized with the capacitance measurements using the host monotonic clock. Each Case~III recording was split into training, validation, and test segments in a 60:20:20 ratio. A 2-s guard interval was left on each side of both split boundaries. Reference angles were linearly interpolated from servo feedback within each segment. A target was retained only if its bracketing feedback samples were no more than 120~ms apart.

The training horizons were 20--1000~ms for $\theta_f$ and 20--500~ms for $\alpha_w$. Both models were trained using the AdamW optimizer for 100 epochs, with a learning rate of $10^{-3}$, weight decay of $10^{-4}$, and a batch size of 256. Training was repeated with three random seeds. Model selection was based on validation MSE, averaged equally across the 15 wind-speed set points and prediction horizons of 50, 100, 200, and 500~ms.

\subsubsection{Flapping-Frequency Estimation}
Flapping frequency is read directly from the oscillator state reconstructed by the flapping-angle branch at the end of the input window. The readout uses the existing trained weights. Reference frequencies were derived offline from the $\theta_f$ servo feedback. No additional frequency estimation model was trained.

\section{RESULTS AND DISCUSSION}
\label{sec:results}
Section~\ref{subsec:sensor_response_characterization} examines electrode resistance under cyclic loading and the sensitivity of the four capacitance channels to force, wind speed, and orientation. The repeatability of each channel under coupled motion is also evaluated. Section~\ref{subsec:wind_results} compares eight classifiers for identifying fixed wind-speed set points as both angles vary. The effects of input history length and rate on classification accuracy are examined. Window-level and block-level accuracies are compared for the CNN, with particular attention to errors at low wind speeds. Section~\ref{subsec:angle_results} compares angle prediction errors across wind speeds and prediction horizons. Comparisons with direct predictors quantify the benefit of the hybrid GRU for each angle. Section~\ref{subsec:frequency_results} evaluates the performance of flapping-frequency estimation. Finally, Section~\ref{subsec:embedded_inference} assesses the feasibility of real-time onboard inference.
\subsection{Sensor Response Characterization}
\label{subsec:sensor_response_characterization}
\begin{figure}[!t]
\centering
\includegraphics[width=\columnwidth]{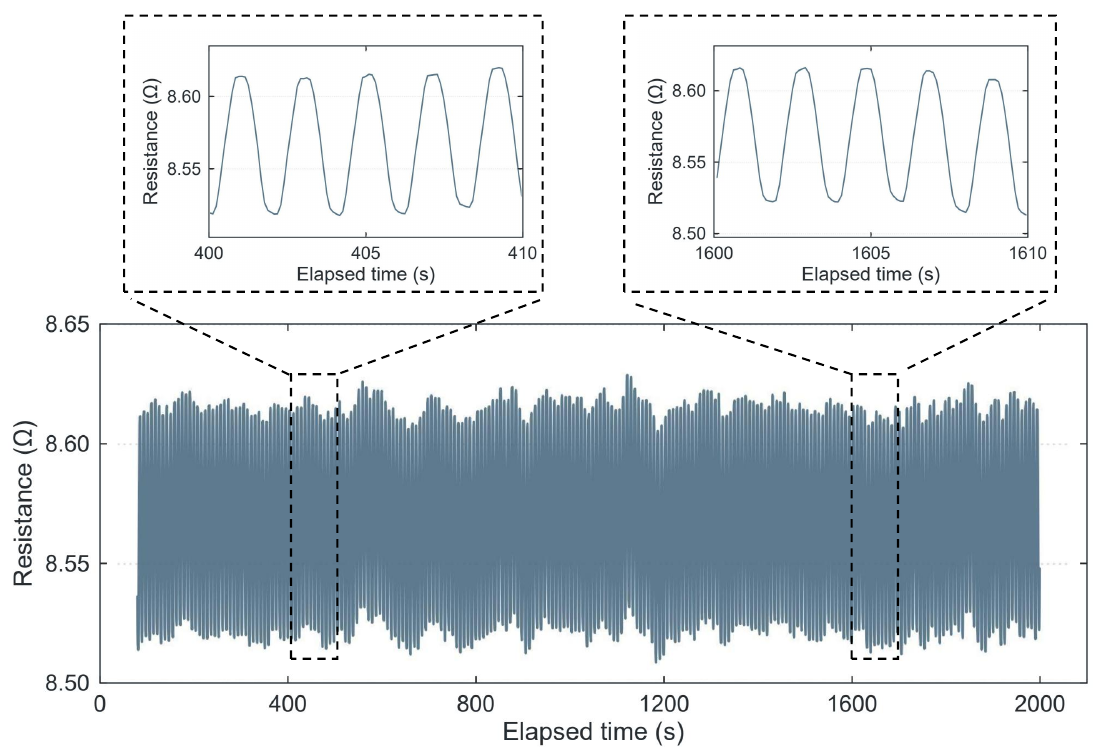}
\caption{Electrode resistance during cyclic loading at a strain amplitude of 10\%. The main panel shows the resistance over elapsed time, and the insets show enlarged views of selected intervals.}
\label{fig:electrode_cycling}
\end{figure}

The first tests examined whether the electrode maintained electrical continuity under repeated strain and how the four channels respond to changes in load and orientation. As shown in Fig.~\ref{fig:electrode_cycling}, the electrode resistance remains between 8.50 and 8.63~$\Omega$ over 1,000 loading--unloading cycles at a strain amplitude of 10\%. This range indicates stable electrical conduction in the electrode specimen under the tested loading~conditions.

For each Case~I recording, the mean relative capacitance change of channel $i$ is calculated as
\begin{equation}
\bar{r}_i=\frac{\bar{C}_i-C_{0,i}}{C_{0,i}}, \qquad i=1,\ldots,4,
\label{eq:static_capacitance_response}
\end{equation}
where $\bar{C}_i$ is the time-averaged capacitance and $C_{0,i}$ is the reference capacitance measured under no-flow conditions with the sensor at its neutral position ($\theta_f=0^\circ$, $\alpha_w=0^\circ$). 

\begin{figure}[!t]
    \centering
    \includegraphics[width=0.9\columnwidth]{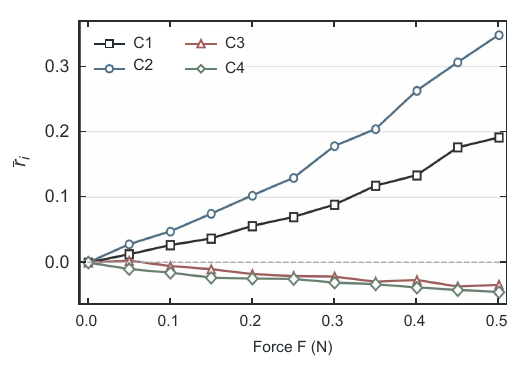}
    \caption{Mean relative capacitance changes of C1--C4 under loading at the center of the artificial feather.}
    \label{fig:force_response}
\end{figure}

To characterize the response to mechanical loading, we applied a force $F$ at the center of the artificial feather using a force gauge and held it constant for 5~s at each load level. As shown in Fig.~\ref{fig:force_response}, the responses of C1 and C2 increase approximately linearly over the tested force range of~0--0.50~N. C2 shows the larger response, reaching a relative capacitance change of approximately 0.35 at 0.50~N,\linebreak compared with 0.19 for C1. C3 and C4 exhibit smaller, predominantly negative~changes.

\begin{figure}[!t]
\centering
\includegraphics[width=\columnwidth]{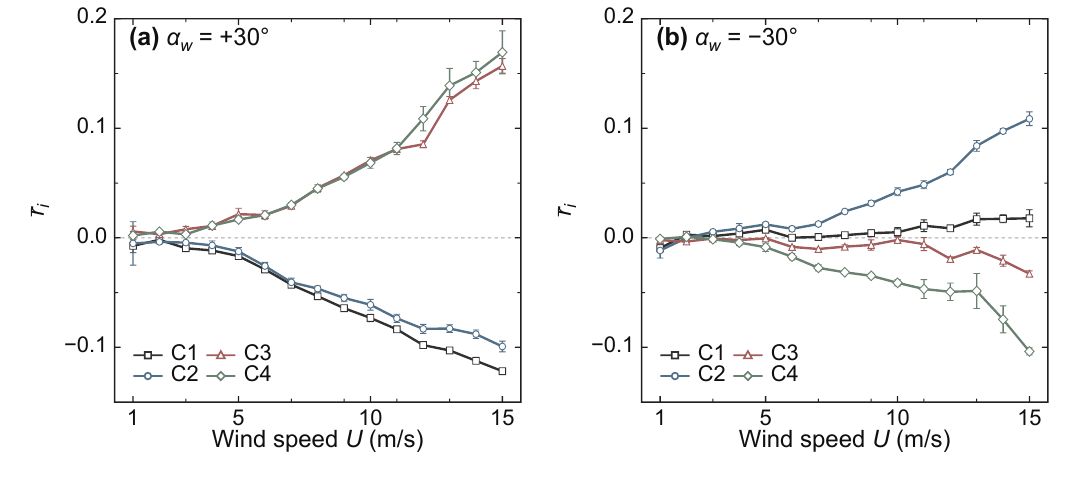}
\caption{Mean relative capacitance change $\bar{r}_i$ as a function of wind speed $U$ at $\theta_f=0^\circ$ for (a) $\alpha_w=+30^\circ$ and (b) $\alpha_w=-30^\circ$.}
\label{fig:wind_response}
\end{figure}

Fig.~\ref{fig:wind_response} compares the mean responses at $\theta_f=0^\circ$ for (a) $\alpha_w=+30^\circ$ and (b) $\alpha_w=-30^\circ$. At both incidence angles, the response curves are relatively flat below approximately 5~m/s, indicating lower sensitivity at low wind speeds. The slopes steepen above this range, suggesting greater sensitivity to wind speed. At $+30^\circ$, C1 and C2 generally decrease as $U$ increases from 1 to 15~m/s, whereas C3 and C4 increase. The channel trends are broadly reversed at $-30^\circ$. The difference in slopes reflects the asymmetric structure of the 	artificial feather, which makes its sensitivity depend on airflow direction.  

\begin{figure}[!t]
\centering
\includegraphics[width=\columnwidth]{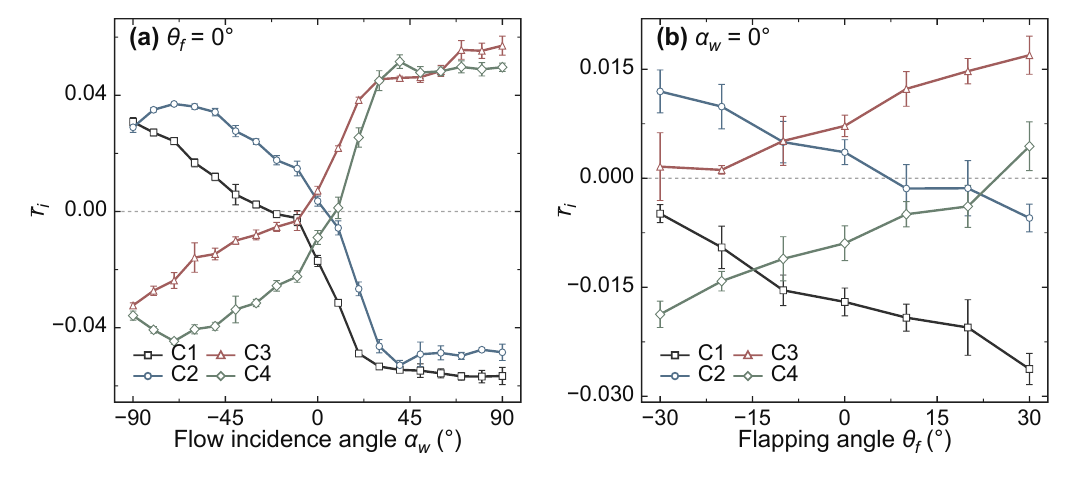}
\caption{Mean relative capacitance change $\bar{r}_i$ at $U=8$~m/s as a function of (a) $\alpha_w$ at $\theta_f=0^\circ$ and (b) $\theta_f$ at $\alpha_w=0^\circ$.}
\label{fig:angle_response}
\end{figure}

Fig.~\ref{fig:angle_response} shows the angle sweeps at $U=8$~m/s. In (a), as $\alpha_w$ varies with $\theta_f$ fixed at $0^\circ$, the capacitance responses of C1--C2 and C3--C4 show pronounced trends in generally opposite directions, with slopes that vary over the sweep. In (b), with $\alpha_w$ fixed at $0^\circ$, the capacitance responses vary more nearly linearly with $\theta_f$ and exhibit larger error bars than in the $\alpha_w$~sweep.

\begin{figure}[!t]
\centering
\includegraphics[width=\columnwidth]{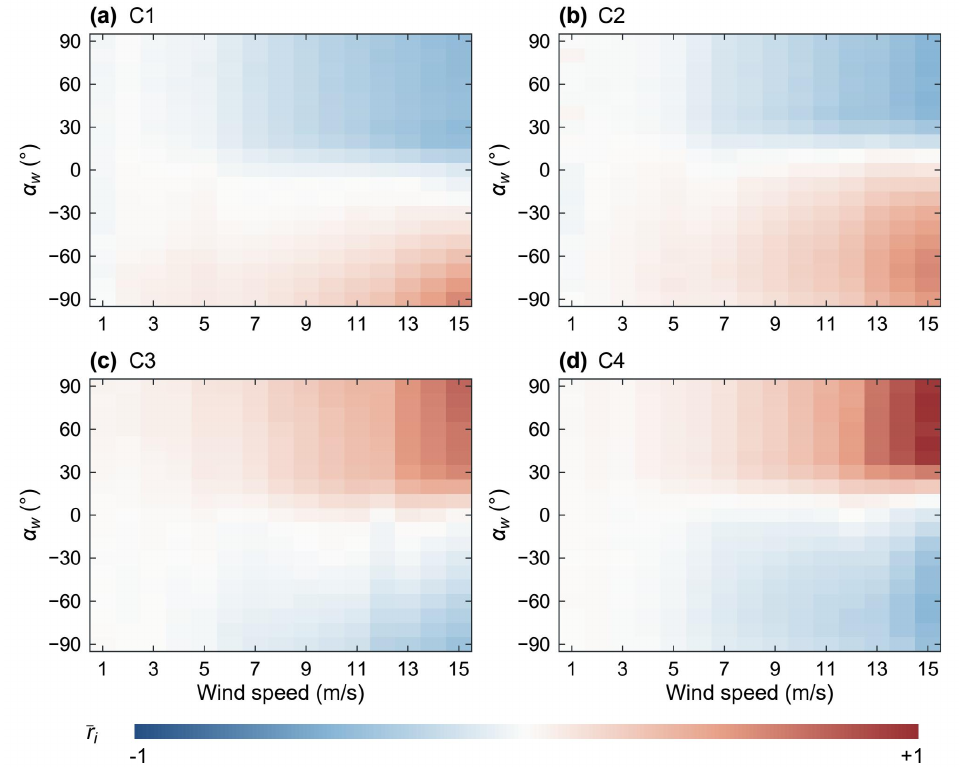}
\caption{Mean relative capacitance change $\bar{r}_i$ of (a) C1, (b) C2, (c) C3, and (d) C4 at $\theta_f=0^\circ$. Each cell represents the average of three repeated measurements. Blue and red indicate negative and positive changes, respectively, with darker colors indicating larger magnitudes.}
\label{fig:response_map}
\end{figure}

Fig.~\ref{fig:response_map} shows the combined effects of wind speed $U$ and flow incidence angle $\alpha_w$ on the four-channel capacitance responses at $\theta_f=0^\circ$. At low wind speeds, the capacitance changes little with $\alpha_w$, indicating low angular sensitivity. As $U$ increases, the responses become more sensitive to changes in $\alpha_w$. For example, the range of $\bar{r}_4$ over the incidence-angle sweep increases from 0.033 at 5~m/s to 0.384 at 15~m/s.

\begin{figure}[!t]
\centering
\includegraphics[width=\columnwidth]{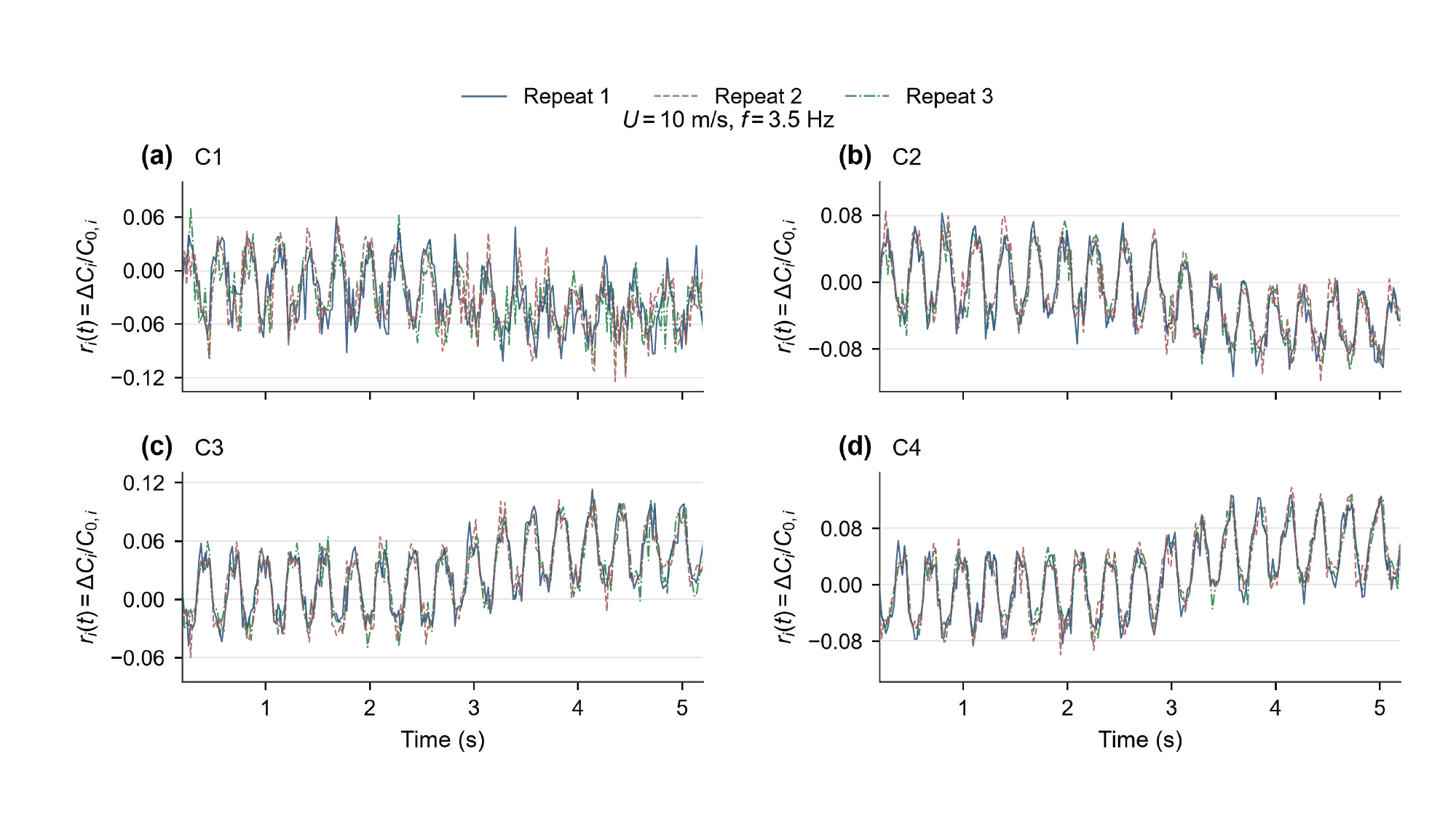}
\caption{$r_i(t)$ over a selected 5-s interval in three repeated Case~II-B runs at $U=10$~m/s and a commanded flapping frequency of 3.5~Hz.}
\label{fig:coupled_repeatability}
\end{figure}

Repeatability under coupled motion was evaluated using the three Case~II-B runs for each combination of motion and wind speed. Fig.~\ref{fig:coupled_repeatability} shows the relative capacitance changes over a selected 5-s interval at $U=10$~m/s and a commanded flapping frequency of 3.5~Hz. Panels (a)--(d) show C1--C4, respectively. Line styles distinguish the three runs. The traces largely overlap and show similar periodic fluctuations. Over the displayed interval, $\alpha_w$ decreases from about $+30^\circ$ to $-30^\circ$, passing through zero. The channels also show slower changes superimposed on the periodic fluctuations. For this example, the root-mean-square deviations of the individual capacitance traces from their pointwise mean are 0.154, 0.131, 0.129, and 0.141~pF for C1--C4, respectively. Across all 615 combinations of motion and wind speed, the channel-wise median deviations based on 0.2-s block averages range from 0.050 to 0.059~pF.

\subsection{Wind-Speed Classification}
\label{subsec:wind_results}
\subsubsection{Experimental Protocol}
The evaluation compared statistical-feature classifiers and deep learning models using the four-channel capacitance signals. ExtraTrees \cite{geurts2006extremely}, random forest (RF) \cite{breiman2001random}, support vector machine (SVM) \cite{cortes1995support}, and XGBoost \cite{chen2016xgboost} were trained using 23 statistical features. The CNN, temporal convolutional network (TCN) \cite{bai2018empirical}, long short-term memory (LSTM) network \cite{hochreiter1997long}, and GRU models process the capacitance sequences directly.

For the sequence-based models, input histories of 1, 2, 3, 4, 6, 8, 10, 12, and 16~s were evaluated while keeping the neural network capacity fixed. Five-fold blocked cross-validation was performed using the first 80\% of each recording, while the remaining 20\% was excluded from this model comparison. Results are reported as the mean and sample standard deviation (SD) across three random seeds. Table~\ref{tab:wind_speed} compares the models using an 8-s input history. The results for the other input history lengths and methods are provided in Supplementary Table~S9.

Inference latency was measured on a workstation with an Intel Core i5-12600KF processor and an NVIDIA GeForce RTX 3060 Ti GPU. CPU inference used a single thread.

\begin{table*}[t]
\caption{Wind-Speed Classification Performance and Inference Latency Using an 8-s Input History}
\label{tab:wind_speed}
\centering
\scriptsize
\setlength{\tabcolsep}{5pt}
\renewcommand{\arraystretch}{1.2}
\resizebox{\textwidth}{!}{%
\begin{tabular}{lccccccc}
\toprule
\makecell[cc]{Model} &
\makecell[cc]{Exact Accuracy\\(\%)} &
\makecell[cc]{Balanced Accuracy\\(\%)} &
\makecell[cc]{Macro-F1} &
\makecell[cc]{MAE\\(m/s)} &
\makecell[cc]{Accuracy within\\$\pm 1$ m/s (\%)} &
\makecell[cc]{CPU Latency\\(ms)} &
\makecell[cc]{GPU Latency\\(ms)} \\
\midrule
ExtraTrees & 77.88 $\pm$ 0.02 & 75.17 $\pm$ 0.03 & 0.750 $\pm$ 0.000 & 0.360 $\pm$ 0.001 & 91.29 $\pm$ 0.04 & 3.982 $\pm$ 0.030 & N/A \\
RF         & 75.49 $\pm$ 0.11 & 72.67 $\pm$ 0.11 & 0.725 $\pm$ 0.001 & 0.394 $\pm$ 0.000 & 90.73 $\pm$ 0.02 & 3.928 $\pm$ 0.135 & N/A \\
SVM        & 77.14 $\pm$ 0.00 & 74.29 $\pm$ 0.00 & 0.743 $\pm$ 0.000 & 0.384 $\pm$ 0.000 & 90.47 $\pm$ 0.00 & 3.023 $\pm$ 0.133 & N/A \\
XGBoost    & 77.13 $\pm$ 0.03 & 74.37 $\pm$ 0.03 & 0.742 $\pm$ 0.000 & 0.369 $\pm$ 0.002 & 91.14 $\pm$ 0.08 & 0.550 $\pm$ 0.032 & N/A \\
CNN        & \textbf{85.87 $\pm$ 0.56} & 84.14 $\pm$ 0.64 & 0.842 $\pm$ 0.007 & 0.207 $\pm$ 0.015 & 95.95 $\pm$ 0.62 & \textbf{0.218 $\pm$ 0.005} & 0.498 $\pm$ 0.003 \\
TCN        & 85.45 $\pm$ 0.78 & 83.70 $\pm$ 0.82 & 0.838 $\pm$ 0.009 & 0.205 $\pm$ 0.015 & 96.15 $\pm$ 0.42 & 1.553 $\pm$ 0.084 & 1.371 $\pm$ 0.165 \\
LSTM       & 81.72 $\pm$ 1.50 & 79.54 $\pm$ 1.79 & 0.794 $\pm$ 0.019 & 0.272 $\pm$ 0.024 & 94.18 $\pm$ 0.77 & 0.811 $\pm$ 0.090 & 0.663 $\pm$ 0.035 \\
GRU        & 85.87 $\pm$ 0.47 & \textbf{84.20 $\pm$ 0.55} & \textbf{0.843 $\pm$ 0.005} & \textbf{0.193 $\pm$ 0.010} & \textbf{96.69 $\pm$ 0.34} & 5.720 $\pm$ 0.050 & \textbf{0.484 $\pm$ 0.009} \\
\bottomrule
\end{tabular}%
}

\vspace{2pt}
\begin{minipage}{\textwidth}
\footnotesize
Classification metrics are reported as mean $\pm$ sample SD across three random seeds. For each seed, predictions from the five held-out folds were pooled over 113,618 common endpoints. Inference latency per 8-s input window is reported as mean $\pm$ sample SD of the median latency measured using the fold-1 model for each seed. Bold values denote the best result in each column.
\end{minipage}
\end{table*}

\subsubsection{Window-Level Classification}
\begin{figure}[!t]
    \centering
    \includegraphics[width=\columnwidth]{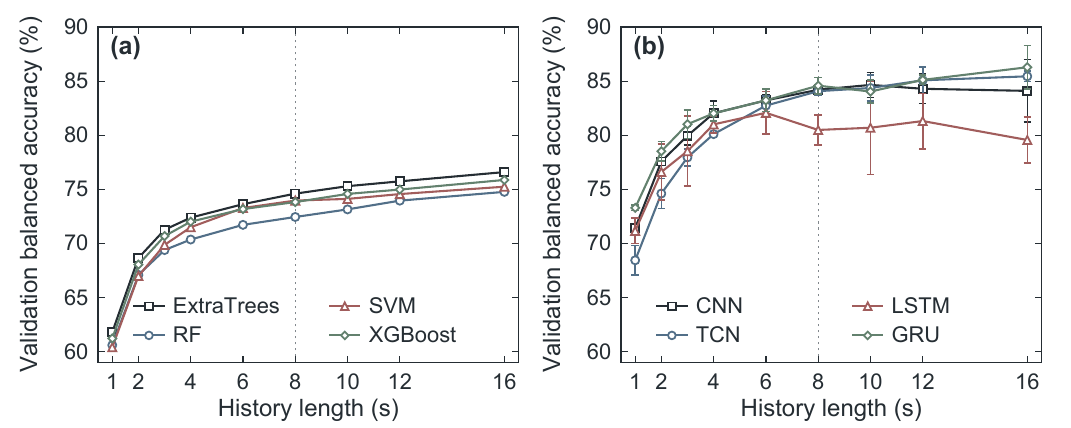}
    \caption{Effect of input history length on wind-speed classification. (a) Statistical-feature classifiers. (b) Sequence-based models. The dashed vertical line indicates the selected 8-s input history. Both panels use the same vertical scale.}
    \label{fig:history_length}
\end{figure}

Fig.~\ref{fig:history_length} compares the validation balanced accuracy across different input history lengths. Among the tested CNN configurations, an 8-s history is the shortest input window whose mean validation balanced accuracy is within 0.5 percentage points of its maximum. Longer histories provide only limited additional gains for the CNN, although some other architectures continue to improve. Therefore, an 8-s history was selected for the model comparison in Table~\ref{tab:wind_speed}.

With an 8-s input history, the CNN achieves an exact classification accuracy of $85.87 \pm 0.56\%$ and a macro-F1 score of $0.8420 \pm 0.0069$. Its accuracy within $\pm 1$~m/s is $95.95 \pm 0.62\%$. The GRU matches the CNN's reported mean exact accuracy ($85.87 \pm 0.47\%$) and achieves a higher accuracy within $\pm 1$~m/s ($96.69 \pm 0.34\%$). Among the statistical-feature classifiers, ExtraTrees achieves the best performance, with an exact accuracy of $77.88 \pm 0.02\%$ and an accuracy within $\pm 1$~m/s of $91.29 \pm 0.04\%$.

The CNN also exhibits low inference latency on the desktop workstation. Processing one 8-s input window requires $0.218 \pm 0.005$~ms on the CPU and $0.498 \pm 0.003$~ms on the GPU. The GRU requires $5.720 \pm 0.050$~ms on the CPU, approximately 26 times the CNN latency. ExtraTrees requires $3.982 \pm 0.030$~ms on the CPU. These results indicate that the CNN provides a favorable balance between classification performance and computational cost. The complete timing procedure is provided in Supplementary Table~S10.

Supplementary Table~S3 shows that, in a five-fold evaluation with seed~42, the four-channel CNN achieves a window accuracy of 85.89\%. Masking one channel reduces accuracy to 28.61\%--37.25\%, with the largest drop when C4 is masked. The CNN trained on the two channel differences achieves 81.74\%. At 1--5~m/s, the differences give slightly higher accuracy than the four channels taken together, 61.33\% versus 60.05\%. At 6--15~m/s, the four-channel CNN achieves 96.51\% compared with 90.13\% for the two differences.

\begin{figure}[!t]
    \centering
    \includegraphics[width=\columnwidth]{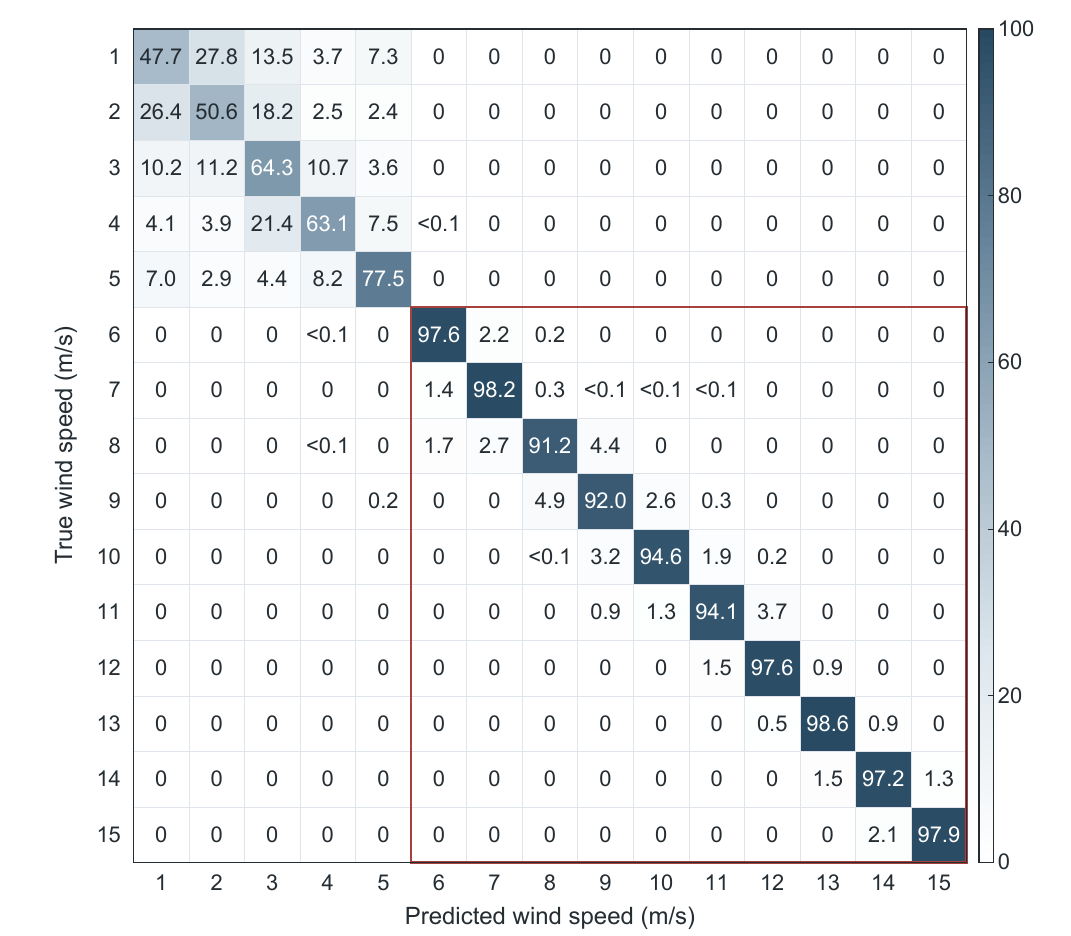}
    \caption{Confusion matrix of the CNN for wind-speed classification using an 8-s input history at 50~Hz. The red box highlights the 6--15~m/s classes, with a mean recall of 95.89\%, compared with 60.63\% for the 1--5~m/s classes. Exact zeros are shown as 0, while positive values below 0.1\% are indicated by $<0.1$.\looseness=-1}
    \label{fig:wind_confusion}
\end{figure}

The CNN confusion matrix in Fig.~\ref{fig:wind_confusion} shows that mean class recall is 95.89\% at 6--15~m/s and 60.63\% at 1--5~m/s. The MAEs in wind speed are 0.041~m/s for 6--15~m/s and 0.608~m/s for 1--5~m/s. The MAE across all 15 set points is 0.207~m/s, as reported in Table~\ref{tab:wind_speed}. The lower recall at low speeds is consistent with the small capacitance changes observed in the static measurements (Fig.~\ref{fig:wind_response}). The limited compliance of the 4-mm-diameter TPU support may constrain deflection under weak aerodynamic loads. The support diameter reflects a trade-off between low-speed sensitivity and the intended operating range of the target large-scale FWAV. 

\subsubsection{Block-Level Classification}
\begin{figure}[!t]
    \centering
    \includegraphics[width=0.8\columnwidth]{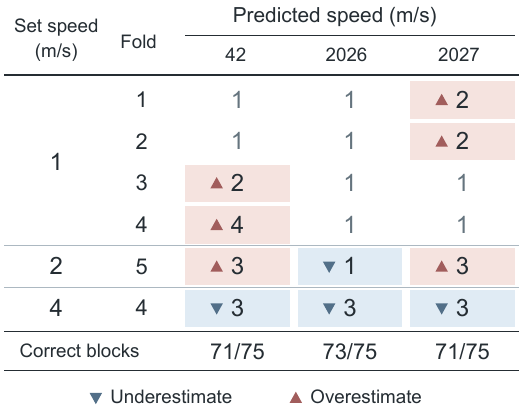}
    \caption{Wind-speed predictions for blocks misclassified in at least one of the three runs. Column headings 42, 2026, and 2027 denote random seeds. Blue and red cells indicate underestimates and overestimates, respectively. The last row gives the number of correct predictions across all 75 blocks.}
    \label{fig:block_classification}
\end{figure}

For each seed, the most frequent predicted class among all windows within a held-out block was assigned to that block. The 15 wind-speed set points and five folds yield 75 block-level decisions per seed. Fig.~\ref{fig:block_classification} shows the six blocks misclassified for at least one seed.

The CNN correctly classifies 71, 73, and 71 of the 75 blocks for seeds 42, 2026, and 2027, respectively. Across the three seeds, block-level accuracy is $95.56 \pm 1.54\%$. Block-level classification errors occur at 1, 2, and 4~m/s, consistent with the concentration of window-level errors at low speeds in~Fig.~\ref{fig:wind_confusion}. Supplementary Table~S11 reports both window- and block-level results.

\subsection{Short-Term Angle Prediction}
\label{subsec:angle_results}
\begin{figure}[!t]
    \centering
    \includegraphics[width=1\columnwidth]{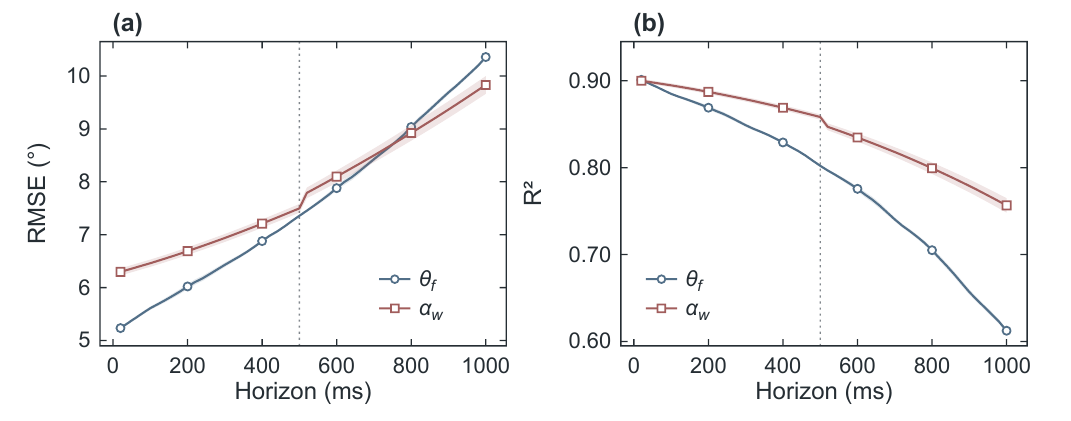}
    \caption{Short-term angle predictions across prediction horizons. (a) RMSE. (b) $R^2$. Curves and shaded bands represent the mean $\pm$ sample SD across three random seeds for $\theta_f$ and $\alpha_w$. The dotted vertical line indicates a 500-ms horizon.}
    \label{fig:angle_lead}
\end{figure}

Table~\ref{tab:angle_prediction} reports current-angle estimates and predictions from the same 7-s capacitance histories. At 0~ms, the RMSEs are $5.12^\circ$ for $\theta_f$ and $6.26^\circ$ for $\alpha_w$. 
Fig.~\ref{fig:angle_lead} shows how prediction error varies with the horizon. At 50~ms, the MAEs are $3.64^\circ$ for $\theta_f$ and $4.29^\circ$ for $\alpha_w$, with corresponding $R^2$ values of 0.895 and 0.898. From 50 to 500~ms, the RMSE increases from $5.38^\circ$ to $7.36^\circ$ for $\theta_f$ and from $6.36^\circ$ to $7.50^\circ$ for $\alpha_w$.

Prediction performance also varies with wind speed (Supplementary Tables~S6 and~S7). At 500~ms, the RMSE for $\theta_f$ ranges from $6.05^\circ$ to $9.76^\circ$ across the 15 wind-speed set points. For $\alpha_w$, the RMSE is $14.19^\circ$ at 1~m/s and ranges from $3.61^\circ$ to $4.87^\circ$ at 9--15~m/s, where $R^2$ ranges from 0.937 to~0.967. 

Among the eight direct predictors in Supplementary Table~S8, the TCN achieves the lowest RMSE of $9.79^\circ$ for $\theta_f$, while the GRU performs best for $\alpha_w$ with an RMSE of $7.59^\circ$. However, the proposed framework achieves the lowest RMSEs for both angles, with $7.36^\circ$ for $\theta_f$ and $7.50^\circ$ for $\alpha_w$. The improvement is more pronounced for $\theta_f$, with a 24.82\% reduction in RMSE compared with the TCN.

Masking any one channel increases the mean RMSE for both angles in Supplementary Table~S4. The largest increase for $\theta_f$ occurs when C4 is masked, from $7.36^\circ$ to $17.55^\circ$. For $\alpha_w$, masking C3 increases the RMSE from $7.50^\circ$ to $11.49^\circ$.

\begin{table}[!t]
\caption{Current-Angle Estimation and Short-Term Prediction on the Case~III Test Set}
\label{tab:angle_prediction}
\centering
\scriptsize
\setlength{\tabcolsep}{3.5pt}
\renewcommand{\arraystretch}{1.15}
\resizebox{\columnwidth}{!}{%
\begin{tabular}{lcccc}
\toprule
Angle & Horizon (ms) & RMSE ($^\circ$) & NRMSE (\%) & $R^2$ \\
\midrule
$\theta_f$ & 0 & 5.12 $\pm$ 0.03 & 30.90 $\pm$ 0.16 & 0.905 $\pm$ 0.001 \\
$\theta_f$ & 50  & 5.38 $\pm$ 0.03 & 32.49 $\pm$ 0.17 & 0.895 $\pm$ 0.001 \\
$\theta_f$ & 100 & 5.61 $\pm$ 0.03 & 33.90 $\pm$ 0.20 & 0.885 $\pm$ 0.001 \\
$\theta_f$ & 200 & 6.02 $\pm$ 0.05 & 36.37 $\pm$ 0.30 & 0.869 $\pm$ 0.002 \\
$\theta_f$ & 500 & 7.36 $\pm$ 0.03 & 44.44 $\pm$ 0.16 & 0.802 $\pm$ 0.001 \\
\addlinespace[3pt]
$\alpha_w$ & 0 & 6.26 $\pm$ 0.06 & 31.36 $\pm$ 0.28 & 0.901 $\pm$ 0.002 \\
$\alpha_w$ & 50  & 6.36 $\pm$ 0.07 & 31.87 $\pm$ 0.34 & 0.898 $\pm$ 0.002 \\
$\alpha_w$ & 100 & 6.46 $\pm$ 0.07 & 32.38 $\pm$ 0.34 & 0.895 $\pm$ 0.002 \\
$\alpha_w$ & 200 & 6.69 $\pm$ 0.07 & 33.53 $\pm$ 0.36 & 0.887 $\pm$ 0.002 \\
$\alpha_w$ & 500 & 7.50 $\pm$ 0.08 & 37.58 $\pm$ 0.41 & 0.858 $\pm$ 0.003 \\
\bottomrule
\end{tabular}%
}
\vspace{2pt}
\begin{minipage}{\columnwidth}
\footnotesize
Values are means $\pm$ sample SD across three seeds. Valid test targets are pooled across all 15 wind speeds for each seed. A horizon of 0~ms denotes estimation at the end of the input window. NRMSE is the RMSE divided by the training-set standard deviation of the corresponding angle, expressed as a percentage.
\end{minipage}
\end{table}

\begin{figure}[!t]
    \centering
    \includegraphics[width=1\columnwidth]{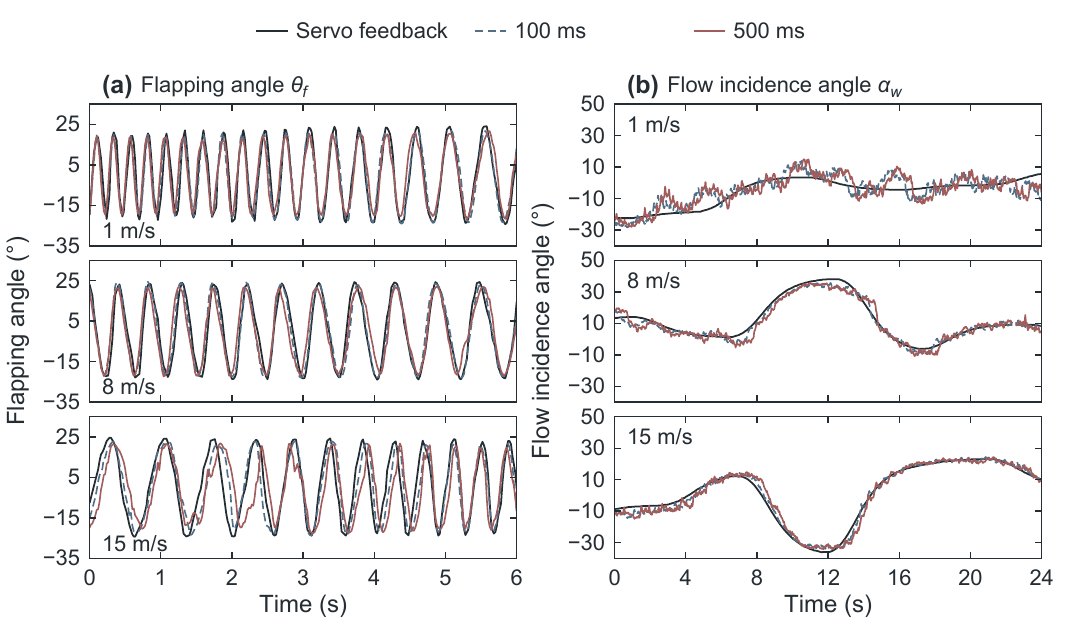}
    \caption{Comparison of predicted and feedback trajectories for (a) $\theta_f$ and (b) $\alpha_w$ at wind speeds of 1, 8, and 15~m/s. Black solid, blue dashed, and red solid curves denote servo feedback, 100-ms predictions, and 500-ms predictions, respectively.}
    \label{fig:angle_trajectories}
\end{figure}

Fig.~\ref{fig:angle_trajectories}(a) compares the predicted $\theta_f$ trajectories with the servo feedback at wind speeds of 1, 8, and 15~m/s. For each angle, the displayed predictions were generated using the configuration selected on the validation set, with seed 42 and a 7-s input history. Predictions were evaluated every 20~ms. The figure plots them at their target times. The 100-ms predictions reproduce the main oscillations in the displayed 6-s windows, with RMSEs of $3.94^\circ$, $4.26^\circ$, and $7.63^\circ$, respectively. At a prediction horizon of 500~ms, the corresponding errors increase to $6.18^\circ$, $6.79^\circ$, and $13.05^\circ$. At 15~m/s, the predictions differ more from the feedback in the timing and amplitude of individual oscillations.

Fig.~\ref{fig:angle_trajectories}(b) shows the corresponding $\alpha_w$ predictions in 24-s test windows. At 8 and 15~m/s, the 100-ms predictions achieve RMSEs of $2.52^\circ$ and $2.35^\circ$, respectively. At 500~ms, the predictions continue to follow the main changes in the feedback, with RMSEs of $3.51^\circ$ and $3.44^\circ$. At 1~m/s, the 500-ms predictions show larger fluctuations around the reference, yielding an RMSE of $6.08^\circ$.

\subsection{Flapping-Frequency Estimation}
\label{subsec:frequency_results}
In flapping-wing aerial vehicles, wingbeat frequency is closely related to motor drive commands and plays an important role in aerodynamic force generation and flight control. Flapping frequency is read directly from the oscillator state reconstructed by the flapping-angle branch of the integrated GRU. The reference frequency is derived from servo feedback.

\begin{figure}[!t]
    \centering
    \includegraphics[width=0.8\columnwidth]{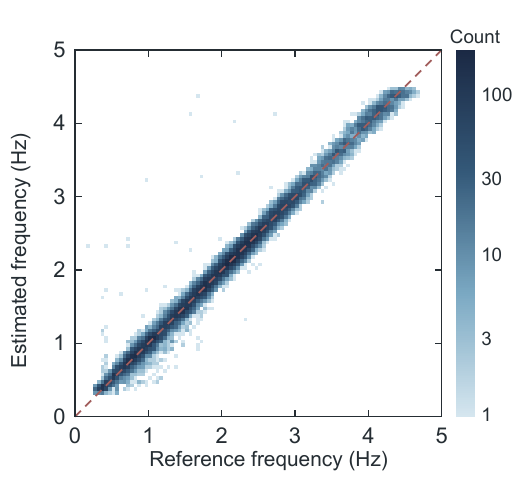}
    \caption{Estimated versus reference flapping frequency for 29,775 test windows. Color indicates the number of windows in each $0.05~\mathrm{Hz}\times0.05~\mathrm{Hz}$ bin on a logarithmic scale. The dashed line indicates equality.}
    \label{fig:frequency_estimation}
\end{figure}

Fig.~\ref{fig:frequency_estimation} compares the estimated and reference frequencies across 29,775 test windows. Most estimates lie close to the identity line. The integrated model achieves an MAE of 0.068~Hz, an RMSE of 0.097~Hz, and an $R^2$ of 0.990. The absolute estimation error remains within 0.2~Hz for 97.38\% of the windows.

\begin{figure}[!t]
    \centering
    \includegraphics[width=0.88\columnwidth]{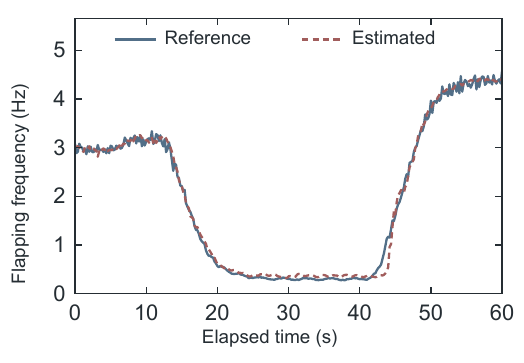}
    \caption{Reference and estimated flapping frequencies at $U=3$~m/s.}
    \label{fig:frequency_trace}
\end{figure}

Fig.~\ref{fig:frequency_trace} shows the estimated and reference frequencies over a 60-s interval at $U=3$~m/s. The estimated frequency closely follows the decrease from approximately 3~Hz to 0.3~Hz. Although a brief delay is observed during the rapid frequency increase at around 43~s, the estimation remains accurate even under rapid frequency variations and random fluctuations. The MAE over this interval is 0.082~Hz.

\subsection{Embedded Inference Performance}
\label{subsec:embedded_inference}

The integrated inference model was benchmarked on an NVIDIA Jetson Orin Nano. The model returned wind-speed outputs, estimates and predictions of $\theta_f$ and $\alpha_w$, and the flapping-frequency estimate. It was executed using FP32 TorchScript with a batch size of one. Each call processed a preassembled $400 \times 4$ input window, corresponding to an 8-s history of the four capacitance channels at 50~Hz. Each timing condition included 100 warm-up calls followed by 1,000 timed calls. The CUDA host-to-host measurement included transferring the input tensor to the GPU, executing the model, and returning all outputs to CPU memory.

\begin{table}[!t]
\caption{Integrated Model Inference Latency on the NVIDIA Jetson Orin Nano}
\label{tab:embedded_latency}
\centering
\small
\begin{tabular}{@{}lrrrr@{}}
\toprule
Execution mode & Mean & P95 & Max & Within 20 ms \\
               & (ms) & (ms) & (ms) & (\%) \\
\midrule
CPU (one thread)  & 63.69 & 84.48 & 114.57 & 0   \\
CUDA (device only) & 5.56 &  6.02 &  10.09 & 100 \\
CUDA (host-to-host) & 5.64 & 7.72 &  11.56 & 100 \\
\bottomrule
\end{tabular}
\end{table}

As shown in Table~\ref{tab:embedded_latency}, CUDA host-to-host inference has a mean latency of 5.64~ms and a 95th-percentile latency of 7.72~ms. The maximum observed latency is 11.56~ms, and all 1,000 timed calls meet the 20~ms budget for a 50-Hz update rate. The single-threaded CPU execution exceeds this budget in every timed call. These results show that GPU-accelerated inference on the tested
embedded platform can process a new input window at each 50-Hz update.

\section{Conclusion}
\label{sec:conclusion}

This work developed a feather-inspired sensor in which deflection of an asymmetric artificial feather deforms a prestretched polydimethylsiloxane membrane, producing four parallel-plate capacitance signals. The four channels from the asymmetric feather jointly encode changes in both airflow and platform orientation. With capacitance inputs at 50~Hz, the CNN achieves an exact wind-speed classification accuracy of 85.87\% across the 1--15~m/s set points and a mean class recall of 95.89\% across the 6--15~m/s set points. Low wind speeds pose the main challenge for both wind-speed classification and flow incidence angle prediction. The proposed framework combines a GRU with harmonic extrapolation and shows a greater improvement over direct prediction for the periodic flapping angle. The integrated GRU also estimates flapping frequency directly from the reconstructed oscillator state with an MAE of 0.068~Hz, without training a separate frequency~estimator.

The higher errors in wind-speed classification and incidence angle prediction at low wind speeds motivate further improvements in sensor sensitivity to weak airflow. The present wind-tunnel experiments reproduced coupled wing motion using a two-degree-of-freedom servo platform. Future work will mount the sensor directly on the wing of a flapping-wing aerial vehicle and evaluate its ability to estimate the wing's flapping angle, flapping frequency, and local angle of attack during~flight.

\bibliographystyle{IEEEtran}
\bibliography{ref}
\end{document}